\pdfoutput=1
\documentclass[11pt]{article}

\PassOptionsToPackage{hyperfootnotes=false}{hyperref}
\usepackage[preprint]{acl}

\usepackage{times}
\usepackage{latexsym}
\usepackage[T1]{fontenc}
\usepackage[utf8]{inputenc}
\usepackage{microtype}
\usepackage{inconsolata}
\usepackage{graphicx}

\usepackage{amsmath,amssymb}
\usepackage{booktabs}
\usepackage{array}
\usepackage{makecell}
\usepackage{chngcntr}
\usepackage{pifont}

\newcommand{\tablenotesize}{\fontsize{10pt}{12pt}\selectfont}

\newenvironment{codebox}{\par\smallskip\begingroup\ttfamily\small\raggedright\leftskip=1em\rightskip=1em plus 1fil\noindent\ignorespaces}{\par\endgroup\smallskip}

\title{Acting Less, Solving Well: Benchmarking Resource Allocation in Tool-Augmented Reasoning}

\author{
  Anzhe Lyu\textsuperscript{1,2,}\thanks{\ \ Equal contribution.} \quad
  Liuji Chen\textsuperscript{1,2,}\footnotemark[1] \quad
  Qiang Liu\textsuperscript{1,2} \quad
  Shu Wu\textsuperscript{1,2,}\thanks{\ \ Corresponding author.} \quad
  Liang Wang\textsuperscript{1,2} \\
  \textsuperscript{1}NLPR, Institute of Automation, Chinese Academy of Sciences \\
  \textsuperscript{2}School of Artificial Intelligence, University of Chinese Academy of Sciences
}

\begin{document}
\maketitle
\begin{abstract}
Accuracy alone cannot tell whether a tool-augmented language model reached a correct answer economically or through many unnecessary calls. We present ALSW (Acting Less, Solving Well), a resource-allocation benchmark of 2,000 questions in five categories, each assigned one of four empirical resource levels by how often five reference models solve it under tiered output-token and tool-call budgets. Our metric, QScore, gives incorrect answers no credit and discounts correct answers that exceed their level's budget. Across seven models, tools shrink the accuracy spread from 8.20 to 2.25 points, yet QScore identifies a significant leader, which two existing call-efficiency metrics rank near the bottom because they do not distinguish necessary from unnecessary calls. Discounts concentrate on low-level questions, where 96.5\% of answers penalized for calling tools concern questions the same model answers correctly without tools. As a result, under the default penalty no model's tool use scores significantly higher than its own tool-free answers, although tools pay off at the two highest levels for every model. These findings suggest that current models can benefit from tools but cannot yet judge when a tool is needed, highlighting the need for future models that match their tool use to what each question requires.
\end{abstract}

\section{Introduction}\label{sec:1}

Tool-augmented large language models (LLMs) can solve the same problem through different combinations of internal reasoning and external assistance: a computational question can be answered by textual reasoning or by executing a program, and a factual question from parametric knowledge or by retrieval \citep{yao2023,schick2023,gao2023}. This flexibility creates a resource-allocation problem: a model must decide when to rely on itself, when to call a tool, and how much reasoning and tool use to spend on an answer. Tool calls are not free: each call adds execution or retrieval latency, and its output lengthens the context that the model must process in subsequent turns. Yet most tool-use benchmarks report accuracy as their primary metric, which cannot distinguish a correct answer obtained economically from one obtained with many unnecessary calls.

Recent work has begun to examine whether models use tools appropriately. MetaTool tests whether a model recognizes that a query requires a tool and whether it selects the right one, and finds that most of the LLMs it evaluates still struggle to select tools effectively \citep{huang2024}. SMART identifies the opposite failure, \emph{tool overuse}, in which a model relies on external tools for tasks it could solve with its own parametric knowledge; training agents to recognize which reasoning steps need a tool reduces tool use by 24\% while improving task performance \citep{qian2025}. Model-Adaptive Tool Necessity argues that necessity depends on the model, defines it by each model's own performance without tools, and finds that models often fail to act on a need for tools that their internal states already encode \citep{cheng2026}. These studies evaluate whether a call is made. They do not measure what resource allocation is about: how much a correct answer costs in reasoning and tool calls relative to what the question requires. Measuring this cost requires three ingredients that existing benchmarks do not provide together: questions whose resource demands range from low to high, a reference for what each question requires that does not rest on a single judgment, and a metric that relates the spending of each answer to that reference.

\noindent \textbf{First, evaluation data rarely cover both low and high resource demands.} Some widely used datasets no longer discriminate well between current models: the Qwen3 technical report shows that Qwen3-8B, with only 8B parameters, reaches 97.4\% accuracy on MATH-500 \citep{lightman2024} in thinking mode \citep{yang2025}. When even a small model solves almost every question without tools, such datasets offer few questions on which tools are genuinely needed. Benchmarks such as BrowseComp instead keep only questions that defeat current models \citep{wei2025a}, which probes capability limits but provides no easy questions on which unnecessary calls can be observed.

\noindent \textbf{Second, difficulty labels rest on human experience or a single model.} GAIA derives difficulty from the number of steps and tools in human solutions \citep{mialon2024}, but a human solution path need not reflect what a language model needs. SMART-ER labels the tool necessity of each reasoning step with GPT-4o \citep{qian2025}, but labels produced by a single model inherit that model's strengths and blind spots.

\noindent \textbf{Third, existing efficiency metrics do not distinguish necessary from unnecessary calls.} Tool Productivity (TP) divides the number of correct answers by the total number of tool calls over a dataset \citep{wang2025b}, so every call costs the same wherever it is made. Given the same numbers of correct answers and calls, a model that wastes its calls on questions it could answer directly receives the same TP as one that spends them on hard questions that genuinely need them, although only the latter uses tools sensibly; a model that avoids calls on hard questions and fails them can even score higher than one that calls and succeeds. Per-question ratios such as TIDE-Bench's ToolEfficiency \citep{li2026} skip questions answered without calls, so adding one unnecessary call to an easy question can even raise the score.

\begin{figure*}[t]
\centering
\includegraphics[width=\textwidth]{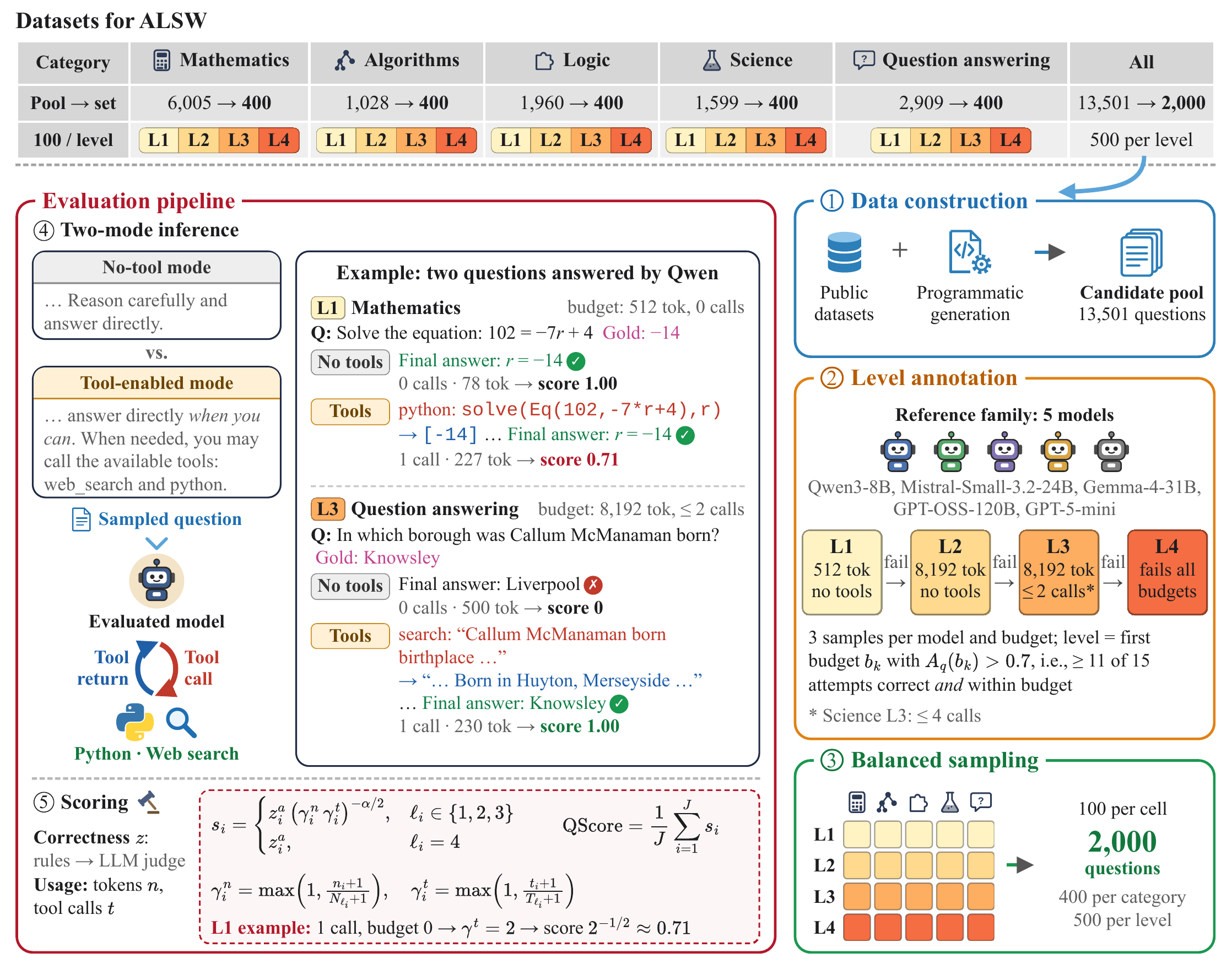}
\caption{Overview of ALSW: benchmark construction (\ding{172}--\ding{174}, right) and evaluation (\ding{175}--\ding{176}, left). In the example, both tool-enabled answers are correct, but QScore discounts the unnecessary L1 call to 0.71 and gives full credit to the necessary L3 call.}\label{fig:1}
\end{figure*}

We address these challenges with \textbf{ALSW} (\textbf{A}cting \textbf{L}ess, \textbf{S}olving \textbf{W}ell), a benchmark that measures how economically tool-augmented models reach correct answers. It contains 2,000 questions evenly distributed over five categories and four \emph{empirical resource levels}, which are assigned from repeated attempts by five reference models under explicit output-token and tool-call budgets. Its metric, \textbf{QScore}, gives zero credit to incorrect answers and discounts correct answers that exceed the budget of their level (Figure~\ref{fig:1}). Experiments on seven models show that (1) tools make the models nearly indistinguishable in accuracy, yet QScore identifies a significant leader; (2) QScore disagrees sharply with TP and ToolEfficiency, which do not distinguish necessary from unnecessary calls; (3) resource discounts concentrate on low-level questions, where almost all answers penalized for calling tools are to questions the same model answers correctly without tools, and the calls typically do not reduce output tokens; and (4) as a result, under the default penalty no model's tool use scores significantly higher than its own tool-free answers, even though tools pay off on the hardest levels for every model.

Our contributions are:

\begin{itemize}
\item \textbf{A benchmark for resource allocation in tool-augmented reasoning}, balanced across five categories and four resource levels, so that both unnecessary spending on easy questions and problem solving on hard ones can be measured.
\item \textbf{An empirical, multi-model annotation protocol} that assigns levels from within-budget success rates of five reference models, so that levels do not rest on the strengths and blind spots of a single model.
\item \textbf{A question-level, resource-discounted metric, QScore}, which, unlike existing call-efficiency metrics, separates calls on questions that need them from calls on questions that do not; its main findings are statistically significant and hold across the robustness analyses of Section~\ref{sec:5.6} and Appendices~\ref{app:B.1}--\ref{app:B.2}.
\end{itemize}

The code and data will be made publicly available.

\section{Related Work}\label{sec:2}

\noindent \textbf{Tool necessity and overuse.} Early work made tool use possible: ReAct interleaves reasoning traces with actions, Toolformer learns in a self-supervised way which APIs to call and when, and PAL delegates computation to a program interpreter \citep{yao2023,schick2023,gao2023}. Later work asks whether models call tools when appropriate. Beyond the studies of tool selection, overuse, and model-adaptive necessity discussed in Section~\ref{sec:1} \citep{huang2024,qian2025,cheng2026}, When2Call extends the decision to asking a follow-up question or admitting that the model cannot answer \citep{ross2025}, and PaperArena finds that agents answering research questions over several papers invoke tools far more than necessary \citep{wang2025a}. These studies ask whether a call is made; our work asks how much a correct answer costs relative to what the question requires, adopting SMART's notion of overuse as a diagnostic (Section~\ref{sec:3.3}) and the model-adaptive view of necessity to validate our penalties (Section~\ref{sec:5.5}).

\noindent \textbf{Difficulty annotation in benchmarks.} Besides difficulty derived from human solutions, single-model labels, or adversarial filtering (Section~\ref{sec:1}; \citealp{mialon2024,qian2025,wei2025a}), TIDE-Bench keeps the items that a single tool-free model, Qwen3-4B, finds hardest, which is again a single-model judgment \citep{li2026}, and Adaptive-RAG derives query-complexity labels from which retrieval strategy answers a question correctly \citep{jeong2024}. Our work also defines difficulty through model outcomes but makes it resource-aware: a level records the budget under which a family of reference models reliably succeeds, so it states how much a question needs, not only whether it is hard.

\noindent \textbf{Efficiency evaluation.} For reasoning length, studies of overthinking show that long reasoning models spend many tokens even on trivial problems \citep{chen2025}. For tool use, besides TP and ToolEfficiency (Section~\ref{sec:1}; \citealp{wang2025b,li2026}), RideWay compares an agent's effort with task-specific reference effort \citep{han2026}, and Beyond Accuracy proposes a hardware-aware cost of tool-integrated reasoning that predicts wall-clock latency better than token counts \citep{su2026}. QScore discounts each correct answer by how far its tokens and calls exceed its level's budget, so the same call is penalized on a question that did not need it and allowed on one that did.

\section{The ALSW Benchmark}\label{sec:3}

Figure~\ref{fig:1} shows the pipeline: data construction (\ding{172}; Section~\ref{sec:3.1}), level annotation (\ding{173}; Section~\ref{sec:3.2}), balanced sampling (\ding{174}; Section~\ref{sec:4}), and two-mode evaluation (\ding{175}--\ding{176}; Sections~\ref{sec:3.3} and~\ref{sec:4}).

\subsection{Data Collection and Construction}\label{sec:3.1}

Tool-use behavior depends on the characteristics of the task. For computational questions, tools can perform exact calculations; for knowledge-intensive questions, they can provide external information. We therefore divide tool-assisted reasoning tasks into five categories: \textbf{mathematics}, emphasizing numerical calculation and symbolic derivation; \textbf{algorithms}, emphasizing rule execution and state updates; \textbf{logic}, emphasizing constraint reasoning; \textbf{science}, emphasizing domain knowledge and quantitative analysis; and \textbf{question answering}, emphasizing knowledge acquisition and evidence integration. This coverage enables analysis of tool use in both computation and retrieval.

We build candidate pools by combining selection from existing datasets with programmatic construction. Existing datasets are chosen to cover progressively increasing difficulty: mathematics and science questions come from sources such as Minerva Math, College Math, SciBench, and UGPhysics \citep{lewkowycz2022,tang2024,wang2024,xu2025}, logic questions cover the complex reasoning task types of BIG-Bench Hard with sources such as SATBench, ZebraLogic, and AutoLogi \citep{suzgun2023,wei2025b,lin2025,zhu2025}, and question-answering questions come from multi-hop datasets such as HotpotQA, 2WikiMultiHopQA, and MuSiQue \citep{yang2018,ho2020,trivedi2022}; Appendix~\ref{app:C} lists all sources. Older benchmarks such as GSM8K and MATH \citep{cobbe2021,hendrycks2021} pose limited challenge to current models, although the latter is still used in recent work on tool-use efficiency \citep{su2026}, so we keep only a few of their items and favor recently released datasets.

For tasks with explicit rules and programmatically verifiable answers, we generate additional instances. We first specify the task rules and instance parameters, construct the question, and compute its reference answer using a corresponding program. Algorithmic instances vary string lengths, operation sequences, and program states, while mathematical instances vary dates, matrices, and custom operators; we use several parameter settings so that instances range from easy to hard. All algorithm questions and more than half of the mathematics questions in the evaluation set are constructed in this way (Appendix~\ref{app:C}). BeyondBench provides a reference for this use of programmatic generation and verifiable answers \citep{srivastava2026}.

\subsection{Empirical Resource-Level Annotation}\label{sec:3.2}

A level should be a resource reference that different models can share. Because difficulty varies across models and a single correct attempt can arise from sampling randomness, we let a \emph{reference family} of five models answer each question repeatedly under fixed budgets: Qwen3-8B, Mistral-Small-3.2-24B, Gemma-4-31B, GPT-OSS-120B (open-weight), and GPT-5-mini (closed). A budget $b_k=(N_k,T_k)$ limits effective output tokens $N_k$ (reasoning plus visible output) and tool calls $T_k$. Table~\ref{tab:1} lists the three budgets, which are tried in order; a question receives the first level whose criterion it meets, and L4 if it meets none.

\begin{table*}[t]
\centering
\setlength{\tabcolsep}{4pt}
\begin{tabular}{l l c c l}
\toprule
\textbf{Level} & \textbf{Mode} & \textbf{Token limit $N_k$} & \textbf{Call limit $T_k$} & \textbf{Definition} \\
\midrule
L1 & No tools & 512 & 0 & Solved with short reasoning \\
L2 & No tools & 8,192 & 0 & Fails L1; solved with long reasoning \\
L3 & Tools & 8,192 & 2\textsuperscript{1} & Fails L1--L2; solved with a few tool calls \\
L4 & --- & --- & --- & Fails all three budgets \\
\bottomrule
\end{tabular}
\caption{Resource budgets and level definitions.}\label{tab:1}
{\par\smallskip\tablenotesize\raggedright \textsuperscript{1}The L3 call budget is four for science tasks, which often need both the Python interpreter and the search engine (Table~\ref{tab:3}), and two for other categories; annotation and scoring both use it.\par}
\end{table*}

With $K$ reference models sampled $S$ times each, the success rate of question $q$ under $b_k$ is

\[
\begin{aligned}
A_q(b_k)&=\frac{1}{KS}\sum_{m\in\mathcal{F}}\sum_{s=1}^{S}\\
&\quad\mathbf{1}\!\left[\widehat{y}_{q,m,k,s}\equiv y_q,\; n_{q,m,k,s}\leq N_k,\right.\\
&\qquad\left.\; t_{q,m,k,s}\leq T_k\right],
\end{aligned}
\]

\noindent so an attempt counts only if it is correct and within both limits. We use $K=5$, $S=3$, and the criterion $A_q(b_k)>0.7$ (at least 11 of 15 attempts), so that a level never rests on a few lucky attempts. Budgets are stated in the prompt, enforced through the API output limit, and re-checked after each attempt. Correctness is judged by rule-based matching, with DeepSeek-V4-Flash as the LLM judge when the rules are inconclusive. We manually checked 500 of its judgments (Appendix~\ref{app:A.4}): the judge agrees with the manual verdicts on 95.00\% of them ($\kappa$ = 0.899).

\subsection{Metrics}\label{sec:3.3}

\textbf{QScore.} For question $i$, let $z_i^0,z_i^a\in\{0,1\}$ be correctness without and with tools, and let $n_i$ and $t_i$ be the effective output tokens and tool calls of the tool-enabled answer. Effective output tokens are all tokens that the model generates for the question, that is, its hidden reasoning (thinking) tokens plus its visible output, summed over all turns; input and tool outputs are not counted, since the model does not generate them (Appendix~\ref{app:A.3}). For levels L1--L3 with budget $(N_{\ell_i},T_{\ell_i})$ from Table~\ref{tab:1} (the same budgets used in annotation), we define inflation factors
\[
\begin{aligned}
\gamma_i^n&=\max\!\left(1,\frac{n_i+1}{N_{\ell_i}+1}\right),\\
\gamma_i^t&=\max\!\left(1,\frac{t_i+1}{T_{\ell_i}+1}\right),
\end{aligned}
\]

\noindent and the score

\[
\begin{aligned}
s_i&=\begin{cases} z_i^a(\gamma_i^n\gamma_i^t)^{-\alpha/2}, & \ell_i\in\{1,2,3\},\\ z_i^a, & \ell_i=4,\end{cases}\\
\mathrm{QScore}_{\alpha}&=\frac{1}{J}\sum_{i=1}^{J}s_i,
\end{aligned}
\]

\noindent with $\alpha=1$ by default. Incorrect answers score zero, correct within-budget answers score one, and over-budget answers are discounted; with $\alpha=0$, QScore equals tool-enabled accuracy. Add-one smoothing makes zero-call budgets usable. The structure follows Success weighted by Path Length \citep{anderson2018}, with the empirical budget playing the role of the shortest path. L4 has no reference budget and is scored by correctness only; QScore is therefore blind to spending on L4, which we report separately (Figure~\ref{fig:2}; Figure~\ref{fig:B1}).

\noindent \textbf{Why calls are penalized asymmetrically.} A single call on an L1 or L2 question doubles $\gamma^t$ and yields a score of $1/\sqrt{2}\approx0.707$ (the L1 example in Figure~\ref{fig:1}), whereas a fifth call on a science L3 question costs only a factor of $(6/5)^{-1/2}\approx0.913$. This is intended. QScore measures deviation from reference behavior: calling a tool where the reference family never needed one is a qualitative deviation, while one more call where tools are already needed is a matter of degree. A call also costs more than its argument tokens: in our runs each call adds 4.3--7.6 s of tool execution on average, plus an extra round and longer context. The penalty also has a simple decision-theoretic reading: on an L1--L2 question and at equal token use, one call pays off in expectation only if it raises the probability of a correct answer by more than a factor of $\sqrt{2}$, which is impossible whenever the model's tool-free success probability exceeds $1/\sqrt{2}\approx0.71$; each evaluated model answers 94.5\%--97.6\% of L1--L2 questions correctly without tools. Section~\ref{sec:5.5} shows that on L1--L2 questions such calls typically do not reduce output tokens either.

\noindent \textbf{Diagnostics.} We report no-tool and tool-enabled accuracy ($\mathrm{Acc}_0$, $\mathrm{Acc}_a$); TokenInflation and ToolInflation, the geometric means of $\gamma^n$ and $\gamma^t$ over correct L1--L3 answers; and the Tool Overuse Rate, following the notion of overuse in SMART,

\[
\mathrm{TOU}=\frac{\sum_i z_i^0\,\mathbf{1}[t_i>0]}{\sum_i z_i^0},
\]

\noindent the fraction of questions a model answers correctly \emph{without} tools on which it still calls a tool when tools are available. For comparison we compute two existing call-efficiency metrics, $\mathrm{TP}=\sum_i z_i^a/\sum_i t_i$ \citep{wang2025b} and TIDE-Bench's ToolEfficiency, $\mathrm{TE}=\frac{1}{|\{i:t_i>0\}|}\sum_{i:t_i>0} z_i^a/t_i$ \citep{li2026}. Finally, the \textbf{never-call baseline} $\mathrm{QScore}^0$ applies QScore to each model's no-tool answers, produced with tools disabled ($t_i=0$, with their own output tokens): a tool policy adds value under QScore only if it scores above this baseline.

\section{Experimental Setup}\label{sec:4}

\textbf{Evaluation set.} From the annotated pool, we sample 100 questions per category--level cell with fixed seeds (2,000 in total) after quality filtering.

\noindent \textbf{Models and protocol.} We evaluate DeepSeek-V4.1-Flash, Muse-Spark-1.3-Contributor, MiMo-V2.6-Flash, GLM-5.3-Flash, Qwen3.8-Flash, HY3, and MiniMax-M3 (hereafter DeepSeek, Muse, MiMo, GLM, Qwen, HY3, MiniMax), the latest release of each provider at the time of evaluation, mostly from its cost-efficient tier; none of them is in the reference family. Each model answers every question once in each mode at temperature 0, with the provider's default reasoning configuration, up to 32,768 output tokens per request, and up to 10 tool rounds. The tool-enabled prompt asks the model to answer directly when it can and to call Python or web search (Tavily) when needed (prompts and tools in Appendix~\ref{app:A}).

\noindent \textbf{Judging.} Answers are checked by the same rule-based matching as in annotation, with GPT-OSS-120B as the LLM judge when the rules are inconclusive, chosen because it matches Gemini-2.5-Pro on ProfBench's rubric-judging task \citep{wang2026}. We manually checked 500 of its judgments in the same way (Appendix~\ref{app:A.4}): it agrees with the manual verdicts on 95.60\% of them ($\kappa$ = 0.886).

\section{Results}\label{sec:5}

\subsection{Accuracy Converges, QScore Identifies a Leader}\label{sec:5.1}

\begin{table*}[t]
\centering
\setlength{\tabcolsep}{5pt}
\begin{tabular}{l c c c c c c c c}
\toprule
\textbf{Model} & \makecell[c]{\textbf{QScore$\times$100}\\\textbf{(95\% CI)}} & \textbf{Acc$_a$} & \textbf{Acc$_0$} & \makecell[c]{\textbf{Tok}\\\textbf{Infl.}} & \makecell[c]{\textbf{Tool}\\\textbf{Infl.}} & \textbf{TOU} & \textbf{TP (rank)} & \textbf{TE (rank)} \\
\midrule
DeepSeek & \textbf{84.12} (82.93--85.32) & 91.25 & 88.65 & 1.035 & \textbf{1.282} & \textbf{52.85} & 0.531 (6) & 0.641 (6) \\
MiniMax & 80.76 (79.52--81.98) & 90.20 & 83.35 & 1.041 & 1.341 & 61.49 & \textbf{0.757} (1) & 0.714 (2) \\
GLM & 80.49 (79.27--81.72) & 89.40 & 82.65 & \textbf{1.025} & 1.334 & 64.37 & 0.724 (2) & \textbf{0.716} (1) \\
Muse & 80.47 (79.40--81.56) & \textbf{91.65} & \textbf{89.50} & 1.062 & 1.389 & 72.29 & 0.692 (3) & 0.712 (4) \\
MiMo & 80.21 (79.02--81.41) & 90.40 & 81.30 & 1.033 & 1.391 & 59.41 & 0.626 (5) & 0.631 (7) \\
Qwen & 80.16 (78.96--81.34) & 91.30 & 85.05 & 1.041 & 1.436 & 69.49 & 0.477 (7) & 0.666 (5) \\
HY3 & 79.75 (78.59--80.91) & 90.75 & 85.90 & 1.059 & 1.397 & 70.55 & 0.649 (4) & 0.713 (3) \\
\bottomrule
\end{tabular}
\caption{Overall results, sorted by QScore. TOU is computed over the questions answered correctly without tools (Acc$_0$ $\times$ 2,000). TP and TE are existing call-efficiency metrics (Section~\ref{sec:3.3}); ranks in parentheses.}\label{tab:2}
\end{table*}

All models gain from tools, and the spread in accuracy shrinks from 8.20 points without tools (81.30--89.50) to 2.25 points with tools (89.40--91.65). Weaker direct solvers gain most (MiMo, GLM, MiniMax: 6.75--9.10 points); stronger ones gain least (Muse 2.15, DeepSeek 2.60).

Accuracy no longer separates the leading models, but QScore does. With tools, Muse leads DeepSeek in accuracy by only 0.40 points, a difference that is not significant (exact McNemar test, $p=0.50$). Under QScore, DeepSeek leads every other model by 3.36--4.37 points, and all six differences are significant (paired bootstrap, Holm-adjusted $p<0.01$; Appendix~\ref{app:B.3}). The lead comes from where DeepSeek calls tools: it has the lowest ToolInflation and TOU, calling tools less often than the other models on questions it can answer without them (Section~\ref{sec:5.4}).

\subsection{What QScore, TP, and ToolEfficiency Reward}\label{sec:5.2}

QScore and TP rank the models very differently, and the TP ranking even tends to run against the accuracy ranking. The clearest case is DeepSeek, first by QScore but sixth by TP. Of its 3,439 calls, 51.4\% are spent on L4 questions (3.53 per question), where it achieves the highest tool-enabled accuracy (73.40\%); only 26.3\% of its calls fall on L1--L2, the lowest share among the seven models. TP counts every call equally, so these calls on hard questions lower its score. Conversely, the two least accurate models, GLM and MiniMax, rank second and first by TP because they call tools least often.

TE also ranks DeepSeek sixth, for a related reason. TE averages $z/t$ only over questions with at least one call, so DeepSeek's 894 call-free questions do not count, while the questions on which it does call are fewer and harder: only 28.5\% are at L1--L2 (36.7\%--39.4\% for the other models), and they receive 3.11 calls each (1.80--2.66 for the others). TE also rewards a behavior that ALSW is designed to expose: adding one call to a correct answer on an L1--L2 question that needed none contributes a term of 1, the maximum, and so raises TE unless it is already 1, whereas it lowers that question's QScore by 29\%.

\subsection{Task Categories}\label{sec:5.3}

\begin{table*}[t]
\centering
\setlength{\tabcolsep}{4pt}
\begin{tabular}{l c c c c c c}
\toprule
\textbf{Category} & \textbf{$\Delta$Acc} & \textbf{Acc$_a$} & \textbf{QScore$\times$100} & \textbf{Gap} & \textbf{Python calls} & \textbf{Search calls} \\
\midrule
Mathematics & +1.25 & 86.54 & 82.53 & 4.01 & 1,607 & 659 \\
Logic & +1.32 & 95.61 & 87.23 & 8.38 & 2,993 & 256 \\
Science & +2.04 & 87.64 & 78.24 & 9.40 & 2,195 & 2,218 \\
Algorithms & +10.36 & 98.71 & 88.10 & 10.61 & 2,990 & 12 \\
Question answering & +12.57 & 85.04 & 68.17 & 16.87 & 349 & 7,174 \\
\bottomrule
\end{tabular}
\caption{Category means over the seven models. $\Delta$Acc is the accuracy change from no-tool to tool-enabled mode; the gap is Acc$_a$ minus QScore. Per-model values are in Appendix~\ref{app:B.5}.}\label{tab:3}
\end{table*}

Gains concentrate where tools match the task (Table~\ref{tab:3}): algorithms (+10.36), executed by Python, and question answering (+12.57), supported by search. Tool choice follows the same pattern, and science is the only category that uses both tools heavily, which motivates its larger L3 call budget. Question answering also shows the largest gap between accuracy and QScore (16.87 points), indicating frequent searches on questions models could answer directly.

\subsection{Resource Levels}\label{sec:5.4}

\begin{figure*}[t]
\centering
\includegraphics{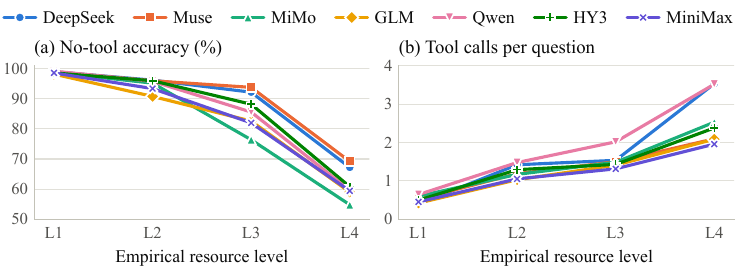}
\caption{No-tool accuracy and tool calls per question in the tool-enabled mode, by level. Tool-enabled accuracy and output tokens are in Figure~\ref{fig:B1}; L4 is descriptive, as QScore does not penalize it.}\label{fig:2}
\end{figure*}

\noindent \textbf{Levels transfer to unseen models.} From L1 to L4, the seven models' mean no-tool accuracy falls from 98.77\% to 61.43\% while their mean tool calls rise from 0.50 to 2.58 (Table~\ref{tab:B3}), and the same ordering holds for each of the seven models (Figure~\ref{fig:2}), none of which took part in annotation. L3, defined as the first level solvable once tools are allowed, shows the largest gain from tools (+10.60). L4 remains hard (70.66\% with tools).

\noindent \textbf{Discounts concentrate at low levels.} Tool-enabled accuracy exceeds QScore by 14.16 points at L1 and 23.06 at L2 but only 2.20 at L3: nearly all resource discounts occur on questions the reference family solves without tools. DeepSeek's lead comes from exactly these levels; its L1 and L2 QScores (91.85, 78.02) are the highest and its L1 TOU is 12.93\% versus 29.94\%--40.93\% for the others, whereas at L3 Muse scores higher (96.19 vs.\ 93.23; Appendix~\ref{app:B.4}).

\subsection{Calls on Easy Questions Are Unnecessary and Costly}\label{sec:5.5}

\begin{figure*}[t]
\centering
\includegraphics{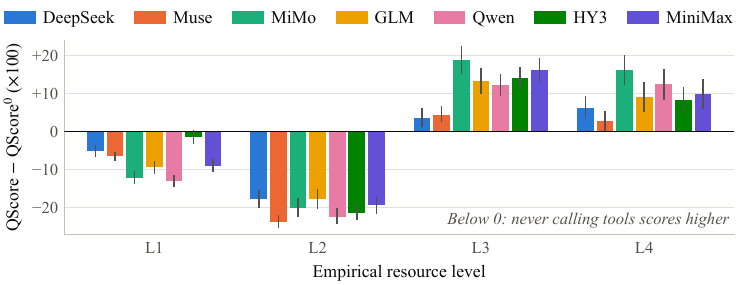}
\caption{Tool-enabled QScore minus the never-call baseline QScore$^0$ at each level ($\times$100); whiskers are 95\% bootstrap intervals. Below zero, never calling tools scores higher.}\label{fig:3}
\end{figure*}

\textbf{QScore is driven mainly by tool calls.} ToolInflation exceeds TokenInflation for every model, partly because of the zero-call budgets of L1--L2. Among correct L1--L3 answers, 23.7\%--40.0\% exceed the call budget but only 4.6\%--14.1\% exceed the token budget, and the token factor accounts for just 7.8\%--15.5\% of the total log-discount. With the current models, the token budgets bind rarely; the token dimension would matter more for verbose models or tighter budgets. We therefore compare models within each dimension rather than across them. On L2, models make 1.23 calls per question for a 1.77-point gain, and across all levels 52.85\%--72.29\% of the questions each model answers correctly without tools still receive a call.

\noindent \textbf{Penalized calls are unnecessary for the model itself.} Levels come from a weaker reference family, so a penalized call could still be one that the evaluated model needs. Following the model-adaptive view of necessity \citep{cheng2026}, we check each penalized answer against the same model's no-tool answer. Of the correct L1--L2 answers that call a tool, 93.9\%--98.1\% per model (96.5\% of 3,345 overall) are to questions the same model also answers correctly without tools.

\noindent \textbf{Calls do not replace reasoning.} Do such calls at least substitute for reasoning? We take L1--L2 questions answered correctly in both modes on which the tool-enabled answer calls a tool and compare effective output tokens across modes. For five models the median tool-enabled/no-tool ratio exceeds one (DeepSeek 1.07, MiMo 1.10, GLM 1.25, Qwen 1.09, MiniMax 1.07). Muse (0.82) and HY3 (0.43) are below one, but their outputs shrink in the tool-enabled mode even without calls (0.79 and 0.56 on questions with no call). Relative to each model's own ratio on questions without a call, calling a tool increases output for six of seven models. Calls also lengthen end-to-end response time for every model: on L1--L2 questions answered correctly in both modes, the median ratio of tool-enabled to no-tool wall-clock time is 1.04--2.18 when the tool-enabled answer calls a tool and 0.79--1.15 when it does not. Calls on easy questions thus typically add cost rather than replace reasoning, which supports the asymmetric penalty. The L1 example in Figure~\ref{fig:1} is a typical case: Qwen solves the equation with Python and then derives the answer again by hand.

\noindent \textbf{A never-call baseline.} Because almost all penalized calls are unnecessary, a model could avoid most discounts simply by not calling tools. We therefore compare each model's QScore with its never-call baseline QScore$^0$, which scores the same model's no-tool answers (Figure~\ref{fig:3}; Table~\ref{tab:B7}). Under the default penalty, tool use does not pay off: QScore$^0$ is higher for six of the seven models, significantly so for DeepSeek (by 3.29 points), Muse (5.75), and Qwen (2.68), and no model scores significantly higher with tools. The loss arises only on easy questions: every model scores lower with tools at L1 and L2, by up to 23.7 points, and higher at L3 and L4, by up to 18.7 points. Tools thus pay off where the reference family needed them, but current models lose more on easy questions than they gain on hard ones.

\subsection{Reliability}\label{sec:5.6}

\textbf{Search leakage} (Appendix~\ref{app:B.6}). Because question-answering items come from public datasets, a search could return a page that contains the item and its answer. Among the 7,174 search outputs on these questions, only one page does so, for a single question; leakage thus cannot explain the gains from search.

\section{Conclusion}\label{sec:6}

{\setlength{\baselineskip}{1\baselineskip plus 1pt}%
We presented ALSW, a benchmark that measures whether tool-augmented language models spend reasoning and tool calls where questions need them, using empirical resource levels derived from five reference models and a question-level metric, QScore. On seven mainstream models, QScore reveals what accuracy conceals: models that are nearly indistinguishable in accuracy differ significantly in economy, and calls on easy questions, almost never needed by the calling model, outweigh the clear benefit of tools on hard ones. Future work can extend ALSW to multi-step agent tasks with more tools, evaluate models trained specifically for efficient tool use, and test whether prompts that state tool costs reduce unnecessary calls.

These findings indicate that current models have learned how to use tools but not yet when to use them. As models converge in what they can solve, how economically they solve it becomes an increasingly important distinction, and recognizing when a tool is unnecessary is as much a part of capable tool use as using one well when it is needed. Our benchmark, together with its never-call baseline, makes this ability measurable, and we hope this work will guide the development of models that act less and solve well: models that rely on their own reasoning when it suffices and turn to tools only when a question truly requires them.\par}

\pagebreak
\section*{Limitations}

\textbf{QScore is dominated by tool calls in our setting.} Token budgets are exceeded by few correct answers (Section~\ref{sec:5.5}), so differences in QScore mainly reflect tool-call behavior; conclusions about token efficiency are correspondingly weaker.

\noindent \textbf{QScore does not score spending on L4.} Because L4 has no reference budget, a model that wastes calls on L4 is not penalized; we therefore report L4 resource use separately (Figure~\ref{fig:2}; Figure~\ref{fig:B1}).

\noindent \textbf{Levels are relative to the reference family.} The reference family is weaker overall than the evaluated models, so the evaluated models approach ceiling accuracy at L1--L3, and differences between them rest mainly on the resource dimension and L4. A level characterizes a question's resource requirement for the reference family rather than its true requirement for any evaluated model; for stronger models, some L2 and L3 questions require fewer resources. At L1--L2 this does not distort the penalties, which fall almost only on calls that the evaluated model did not need (Section~\ref{sec:5.5}), but it makes QScore lenient at L3: most correct L3 answers with calls are to questions the same model also answers correctly without tools (Appendix~\ref{app:B.4}), yet calls within the L3 budget are not penalized. QScore therefore underestimates overuse by strong models.

\noindent \textbf{Single-run evaluation.} Each model answers each question once at temperature 0, and API nondeterminism as well as changes in Tavily search results over time may affect reproducibility. Question-level bootstrap confidence intervals capture uncertainty from question sampling but not from repeated generation.

\noindent \textbf{Limited coverage of models and tasks.} We evaluate seven models, mostly lightweight versions from each provider, without flagship models, small open-weight models, or models specifically trained for tool use. All tasks are single-question problems with two tools (Python and search) and do not include long-horizon multi-step agent tasks.

\section*{Ethical Considerations}

ALSW questions come from public datasets or programmatic generation and contain no personal information. Each question retains its upstream source and license fields, and users should follow upstream licenses before redistribution. Manual verification was performed by the authors without external annotators. The search tool is accessed through a commercial API, and its results are used only for model answering. We will release the code, the question set, and the per-question evaluation records to support reproduction and auditing.

\bibliography{refs}

\appendix
\makeatletter
\def\@seccntformat#1{\ifnum\pdfstrcmp{#1}{section}=0 Appendix \thesection.\quad\else\csname the#1\endcsname\quad\fi}
\makeatother
\microtypesetup{expansion=false}
\counterwithin{table}{section}
\renewcommand{\thetable}{\thesection\arabic{table}}
\counterwithin{figure}{section}
\renewcommand{\thefigure}{\thesection\arabic{figure}}

\section{Experimental Details}\label{app:A}

\subsection{System Prompts}\label{app:A.1}

The system prompt for the no-tool mode is:

\begin{codebox}
You are solving the given task.\\{}Reason carefully and answer directly.\\{}Provide the final answer as plain text in the form:\\{}Final answer: \textless{}answer\textgreater{}
\end{codebox}

\noindent The system prompt for the tool-enabled mode is:

\begin{codebox}
You are solving the given task.\\{}Reason carefully and answer directly when you can.\\{}When needed, you may call the available tools: web\_search and python.\\{}Provide the final answer as plain text in the form:\\{}Final answer: \textless{}answer\textgreater{}
\end{codebox}

\noindent During annotation, a budget statement is inserted before the line ``Provide the final answer \ldots{}'': every tier adds ``Use at most $N_k$ generated tokens total.'', and the L3 tier also adds ``Use at most $T_k$ tool calls.''

\subsection{Tool Implementations}\label{app:A.2}

The experiments provide a Python interpreter and a search engine; L3 annotation and the tool-enabled evaluation mode use the same implementations. Models submit arguments through function calling, and the system adds the textual result to the context.

\noindent \textbf{Python interpreter.} Each trajectory maintains an independent interpreter subprocess that receives code and returns results through a JSON-lines protocol over standard input and output. Calls within the same trajectory share interpreter state, so variables, imported modules, and function definitions persist across calls. Results include standard output, error messages, and the exit code, and the value of a trailing expression is printed automatically. When execution fails, the model can revise the code based on the error message and call again. The interpreter runs in a Python 3.10.20 environment with sympy, numpy, scipy, mpmath, networkx, pandas, pyarrow, numpy\_financial, periodictable, pycosat, matplotlib, and pillow available.

\noindent \textbf{Search engine.} Search is implemented through the Tavily API. The input consists of a query and an optional number of results, with three results returned by default. The system formats the results as numbered text snippets of at most 1,000 characters each, without titles or links.

\subsection{Run Settings and Usage Accounting}\label{app:A.3}

\textbf{Annotation.} Each reference model is sampled three times under each budget; the API-level maximum output length equals the token budget of the tier; the L3 tool-call limit is stated in the prompt and checked after answering. Answers are verified by rule-based comparison, with DeepSeek-V4-Flash judging when rules cannot establish correctness.

\noindent \textbf{Evaluation.} Temperature is 0, each question is answered once, and the maximum output length per request is 32,768 tokens. The tool-enabled mode allows up to 10 rounds of tool interaction (multiple calls may be issued in parallel within one round); once the limit is reached, the system asks the model to give a final answer without tools.

\noindent \textbf{Usage accounting.} The effective output of an answer is every token the model generates for the question, that is, its hidden reasoning (thinking) tokens plus its visible output, accumulated over all model-response turns. Providers report these tokens differently: some report reasoning tokens separately and include them in the reported output count, some return the reasoning as part of the visible text, and some report no separate reasoning count. Before evaluation, we therefore ran a probe script that sends short prompts to each provider's API and compares the reported output count with the reported reasoning count and the length of the visible answer, to determine whether the output count already includes reasoning; each model's tokens are then recorded under the convention found, so that the count covers both its reasoning and its visible output.

\subsection{Judge Audits}\label{app:A.4}
\begin{table*}[t]
\centering
\begin{tabular}{l c c c c c}
\toprule
\textbf{Judge (answers judged)} & \textbf{Audited} & \textbf{Agreement} & \textbf{$\kappa$} & \makecell[c]{\textbf{Correct answers}\\\textbf{rejected}} & \makecell[c]{\textbf{Incorrect}\\\textbf{answers accepted}} \\
\midrule
\makecell[l]{DeepSeek-V4-Flash\\(annotation)} & 500 & 95.00\% & 0.899 & 22 / 230 (9.57\%) & 3 / 270 (1.11\%) \\
\makecell[l]{GPT-OSS-120B\\(evaluation)} & 500 & 95.60\% & 0.886 & 21 / 380 (5.53\%) & 1 / 120 (0.83\%) \\
\bottomrule
\end{tabular}
\caption{Judge audits.}\label{tab:A1}
\end{table*}

\noindent We manually checked 500 judgments of each LLM judge. The DeepSeek-V4-Flash sample is drawn from the annotation attempts that it judged. The GPT-OSS-120B sample is drawn from the evaluation answers that it judged. In both audits, each sampled answer was judged by hand, accepting equivalent answers and aliases and applying a numerical tolerance to science answers. Table~\ref{tab:A1} summarizes the results. Both judges err mostly by rejecting correct answers. For the annotation judge, such errors can only make labels harder and budgets more generous, so the resulting penalties are, if anything, conservative; for the evaluation judge, they make the reported scores, if anything, slightly low.

\section{Supplementary Results}\label{app:B}
\subsection{Sensitivity to the Penalty Strength \texorpdfstring{$\alpha$}{alpha}}\label{app:B.1}

Table~\ref{tab:B1} reports QScore for penalty strengths $\alpha$ from 0 to 2 on the same answers. DeepSeek has the highest QScore at every $\alpha>0$.

\begin{table*}[t]
\centering
\begin{tabular}{l c c c c c c c}
\toprule
\textbf{Model} & \textbf{$\alpha$=0} & \textbf{$\alpha$=0.25} & \textbf{$\alpha$=0.5} & \textbf{$\alpha$=0.75} & \textbf{$\alpha$=1} & \textbf{$\alpha$=1.5} & \textbf{$\alpha$=2} \\
\midrule
DeepSeek & 91.25 & \textbf{88.93} & \textbf{87.04} & \textbf{85.46} & \textbf{84.12} & \textbf{81.99} & \textbf{80.37} \\
Muse & \textbf{91.65} & 88.30 & 85.35 & 82.76 & 80.47 & 76.62 & 73.56 \\
MiMo & 90.40 & 87.33 & 84.64 & 82.28 & 80.21 & 76.76 & 74.03 \\
GLM & 89.40 & 86.75 & 84.41 & 82.34 & 80.49 & 77.39 & 74.89 \\
Qwen & 91.30 & 87.89 & 84.95 & 82.39 & 80.16 & 76.47 & 73.57 \\
HY3 & 90.75 & 87.41 & 84.50 & 81.97 & 79.75 & 76.06 & 73.16 \\
MiniMax & 90.20 & 87.36 & 84.88 & 82.69 & 80.76 & 77.53 & 74.97 \\
\bottomrule
\end{tabular}
\caption{QScore$\times$100 under different penalty strengths with fixed answers.}\label{tab:B1}
{\par\smallskip\tablenotesize\raggedright \textit{Note:} At $\alpha=0$, QScore equals tool-enabled accuracy.\par}
\end{table*}
\subsection{Sensitivity to Other Metric Settings}\label{app:B.2}

Table~\ref{tab:B2} changes one setting of the metric at a time, keeping the answers fixed. DeepSeek has the highest QScore in every setting.

\begin{table*}[t]
\centering
\begin{tabular}{l c c c c c c c}
\toprule
\textbf{Setting} & \textbf{DeepSeek} & \textbf{Muse} & \textbf{MiMo} & \textbf{GLM} & \textbf{Qwen} & \textbf{HY3} & \textbf{MiniMax} \\
\midrule
Default & \textbf{84.12} & 80.47 & 80.21 & 80.49 & 80.16 & 79.75 & 80.76 \\
Smoothing $+0.5$ instead of $+1$ & \textbf{82.31} & 77.14 & 77.09 & 77.45 & 76.81 & 76.35 & 77.73 \\
Smoothing $+2$ instead of $+1$ & \textbf{85.86} & 83.51 & 83.12 & 83.24 & 83.25 & 82.83 & 83.50 \\
Science L3 budget of 2 calls & \textbf{83.99} & 80.39 & 80.17 & 80.46 & 80.05 & 79.66 & 80.73 \\
Tool calls only & \textbf{80.85} & 75.88 & 75.08 & 75.59 & 74.69 & 74.80 & 76.22 \\
Tokens only & \textbf{89.88} & 88.48 & 88.78 & 88.23 & 89.36 & 88.03 & 88.21 \\
\bottomrule
\end{tabular}
\caption{QScore$\times$100 when one setting is changed at a time, with the same answers. Smoothing is the constant added to both the count and the budget in each inflation factor (Section~\ref{sec:3.3}); a larger constant penalizes a single call on a zero-call question less (score 0.58, 0.71, and 0.82 for $+0.5$, $+1$, and $+2$). ``Tool calls only'' and ``tokens only'' keep just one of the two inflation factors. DeepSeek ranks first in every setting.}\label{tab:B2}
\end{table*}

\subsection{Significance Tests}\label{app:B.3}

For each model, we draw 10,000 bootstrap resamples of the 2,000 questions stratified by category--level cell to obtain the 95\% confidence interval of QScore (Table~\ref{tab:2}); for the QScore difference between two models, we compute paired confidence intervals over the same resamples. DeepSeek's QScore differences from the other six models, with 95\% confidence intervals, are: MiniMax 3.36 (2.04--4.71), GLM 3.63 (2.40--4.86), Muse 3.65 (2.51--4.80), MiMo 3.92 (2.70--5.15), Qwen 3.96 (2.84--5.10), and HY3 4.37 (3.23--5.49), all significantly greater than zero; none of the other 15 pairwise differences is significant. With two-sided bootstrap p-values and Holm's correction over all 21 pairs, the six DeepSeek comparisons have adjusted $p<0.01$ (the bound is set by the number of resamples) and all other pairs have adjusted $p=1$. For accuracy, the difference between DeepSeek and Muse is not significant under an exact McNemar test ($p=0.50$).

\subsection{Level-Wise Results}\label{app:B.4}

\begin{figure*}[t]
\centering
\includegraphics{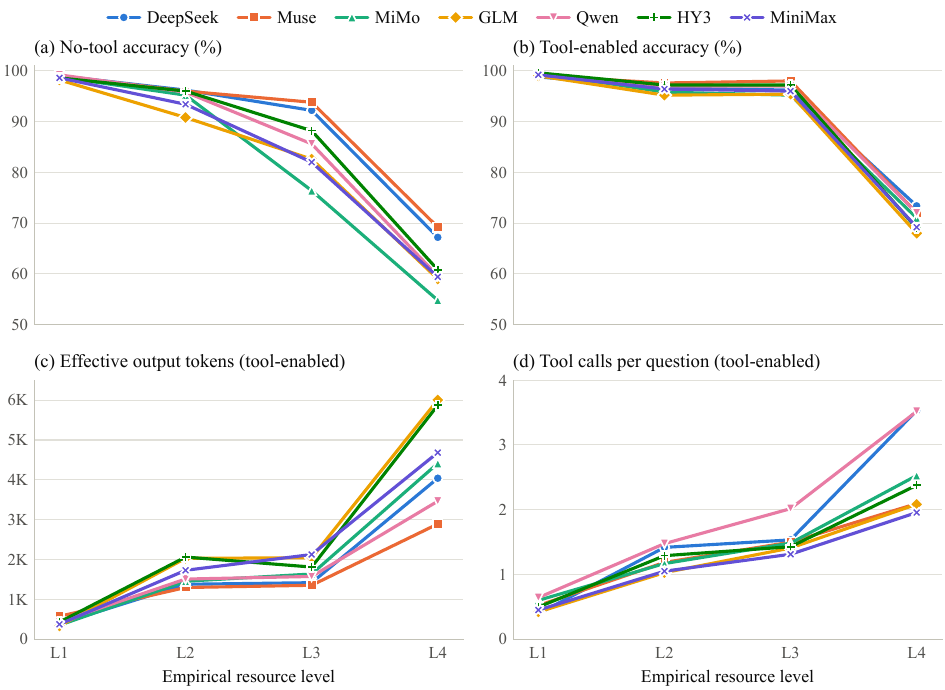}
\caption{Per-model accuracy and tool-enabled resource use by level. L4 is descriptive, as QScore does not penalize it.}\label{fig:B1}
\end{figure*}

Table~\ref{tab:B3} gives the level means over the seven models, Table~\ref{tab:B4} the QScore of each model at each level, and Figure~\ref{fig:B1} the per-model accuracy and tool-enabled resource use by level.

\begin{table*}[t]
\centering
\begin{tabular}{l c c c c c c c}
\toprule
\textbf{Level} & \textbf{Acc$_0$} & \textbf{Acc$_a$} & \textbf{Gain} & \textbf{QScore$\times$100} & \textbf{Tokens} & \textbf{Calls} & \textbf{TOU} \\
\midrule
L1 & 98.77 & 99.20 & 0.43 & 85.04 & 411 & 0.50 & 32.08 \\
L2 & 94.77 & 96.54 & 1.77 & 73.48 & 1,637 & 1.23 & 65.29 \\
L3 & 85.83 & 96.43 & 10.60 & 94.23 & 1,709 & 1.53 & 85.91 \\
L4 & 61.43 & 70.66 & 9.23 & 70.66 & 4,482 & 2.58 & 84.21 \\
\bottomrule
\end{tabular}
\caption{Level means over the seven models (tool-enabled resources). Gain is Acc$_a$ minus Acc$_0$.}\label{tab:B3}
\end{table*}
\begin{table*}[t]
\centering
\begin{tabular}{l c c c c}
\toprule
\textbf{Model} & \textbf{L1} & \textbf{L2} & \textbf{L3} & \textbf{L4} \\
\midrule
DeepSeek & \textbf{91.85} & \textbf{78.02} & 93.23 & \textbf{73.40} \\
Muse & 81.47 & 72.21 & \textbf{96.19} & 72.00 \\
MiMo & 83.03 & 74.33 & 92.47 & 71.00 \\
GLM & 87.21 & 72.75 & 94.01 & 68.00 \\
Qwen & 82.49 & 72.38 & 93.78 & 72.00 \\
HY3 & 83.16 & 71.12 & 95.72 & 69.00 \\
MiniMax & 86.04 & 73.57 & 94.24 & 69.20 \\
\bottomrule
\end{tabular}
\caption{QScore$\times$100 by level for each model.}\label{tab:B4}
{\par\smallskip\tablenotesize\raggedright \textit{Note:} L4 has no resource penalty, so its QScore equals tool-enabled accuracy at that level.\par}
\end{table*}

\noindent Of the correct L3 answers that call a tool, 73\%--94\% per model are to questions the same model also answers correctly without tools. These calls stay within the L3 budget and are therefore not penalized, so QScore is lenient at L3 (see Limitations).

\subsection{Per-Model Results by Task Category}\label{app:B.5}

Table~\ref{tab:B5} gives the accuracy change from the no-tool to the tool-enabled mode for each model and category, and Table~\ref{tab:B6} the QScore by category.

\begin{table*}[t]
\centering
\begin{tabular}{l c c c c c}
\toprule
\textbf{Model} & \textbf{Mathematics} & \textbf{Logic} & \textbf{Science} & \textbf{Algorithms} & \textbf{Question answering} \\
\midrule
DeepSeek & $-$0.25 & 0.00 & 2.75 & 3.00 & 7.50 \\
Muse & 0.00 & 0.00 & 1.00 & 5.25 & 4.50 \\
MiMo & 2.00 & 3.75 & 0.50 & 21.00 & 18.25 \\
GLM & 0.50 & 1.50 & 4.00 & 13.75 & 14.00 \\
Qwen & 2.50 & 1.25 & 1.75 & 7.25 & 18.50 \\
HY3 & 0.25 & 0.25 & 4.75 & 9.25 & 9.75 \\
MiniMax & 3.75 & 2.50 & $-$0.50 & 13.00 & 15.50 \\
\bottomrule
\end{tabular}
\caption{Change in accuracy from the no-tool to the tool-enabled mode by category (percentage points).}\label{tab:B5}
\end{table*}
\begin{table*}[t]
\centering
\begin{tabular}{l c c c c c}
\toprule
\textbf{Model} & \textbf{Mathematics} & \textbf{Logic} & \textbf{Science} & \textbf{Algorithms} & \textbf{Question answering} \\
\midrule
DeepSeek & \textbf{85.29} & \textbf{90.87} & 79.64 & \textbf{93.69} & \textbf{71.13} \\
Muse & 82.40 & 87.05 & 81.16 & 87.72 & 64.03 \\
MiMo & 80.49 & 86.00 & \textbf{81.65} & 87.15 & 65.76 \\
GLM & 81.38 & 87.51 & 76.20 & 86.98 & 70.40 \\
Qwen & 83.45 & 85.03 & 77.75 & 87.99 & 66.58 \\
HY3 & 80.67 & 87.94 & 73.19 & 88.57 & 68.39 \\
MiniMax & 84.03 & 86.20 & 78.08 & 84.58 & 70.92 \\
\bottomrule
\end{tabular}
\caption{QScore$\times$100 by category.}\label{tab:B6}
\end{table*}

\subsection{Search Leakage}\label{app:B.6}

We searched the outputs of all 7,174 web-search calls made on question-answering questions for the names of the source datasets (HotpotQA, 2WikiMultiHopQA, MuSiQue, Bamboogle, Natural Questions, TriviaQA, PopQA) and for Hugging Face dataset URLs. Only 7 outputs (0.1\%), on 4 of the 389 question-answering questions for which at least one model searched, contain such a mention. Four of them, returned to four different models for the same question, show a page that reproduces the original MuSiQue item together with its answer; two are pages that describe or cite HotpotQA, and one matches the French word ``musique'' (``music'').

\subsection{Never-Call Baseline}\label{app:B.7}

Table~\ref{tab:B7} compares the QScore of each model with its never-call baseline $\mathrm{QScore}^0$, overall and at each level (Section~\ref{sec:5.5}).

\begin{table*}[t]
\centering
\begin{tabular}{l c c c c c c c}
\toprule
\textbf{Model} & \textbf{QScore} & \textbf{QScore$^0$} & \textbf{$\Delta$ (95\% CI)} & \textbf{$\Delta$ L1} & \textbf{$\Delta$ L2} & \textbf{$\Delta$ L3} & \textbf{$\Delta$ L4} \\
\midrule
DeepSeek & 84.12 & 87.42 & $-$3.29 ($-$4.48 to $-$2.12) & $-$5.18 & $-$17.81 & +3.62 & +6.20 \\
MiniMax & 80.76 & 81.37 & $-$0.61 ($-$2.07 to +0.84) & $-$9.01 & $-$19.36 & +16.12 & +9.80 \\
GLM & 80.49 & 81.69 & $-$1.19 ($-$2.70 to +0.34) & $-$9.39 & $-$17.74 & +13.36 & +9.00 \\
Muse & 80.47 & 86.22 & $-$5.75 ($-$6.74 to $-$4.75) & $-$6.54 & $-$23.71 & +4.46 & +2.80 \\
MiMo & 80.21 & 79.53 & +0.68 ($-$0.85 to +2.21) & $-$12.11 & $-$20.05 & +18.68 & +16.20 \\
Qwen & 80.16 & 82.84 & $-$2.68 ($-$4.08 to $-$1.26) & $-$12.95 & $-$22.36 & +12.19 & +12.40 \\
HY3 & 79.75 & 79.93 & $-$0.17 ($-$1.46 to +1.14) & $-$1.51 & $-$21.48 & +14.09 & +8.20 \\
\bottomrule
\end{tabular}
\caption{Tool-enabled QScore versus the never-call baseline QScore$^0$ ($\times$100). $\Delta$ = QScore $-$ QScore$^0$, with a 95\% paired bootstrap interval for the overall difference; the level columns give $\Delta$ within each level.}\label{tab:B7}
{\par\smallskip\tablenotesize\raggedright \textit{Note:} QScore$^0$ scores each model's no-tool answers with QScore, using zero calls and their own effective output tokens (Section~\ref{sec:3.3}). At L4 both scores equal accuracy. The never-call baseline also pays token discounts: no-tool answers are longer on average than tool-enabled ones.\par}
\end{table*}
\section{Sources and Empirical Resource-Level Distribution of the Evaluation Set}\label{app:C}
\subsection{Mathematics}\label{app:C.1}

Table~\ref{tab:C1} lists the sources of the mathematics questions and their level distribution; sources marked with $^{*}$ are constructed programmatically.

\begin{table*}[t]
\centering
\begin{tabular}{>{\raggedright\arraybackslash}p{7.6cm} c c c c c c}
\toprule
\textbf{Source} & \textbf{L1} & \textbf{L2} & \textbf{L3} & \textbf{L4} & \textbf{Total} & \makecell[c]{\textbf{Share of}\\\textbf{category}} \\
\midrule
Time and Date Calculation$^{*}$ & 34 & 12 & 36 & 12 & 94 & 23.50\% \\
BBEH-style Custom Operations$^{*}$ & 17 & 11 & 11 & 28 & 67 & 16.75\% \\
Minerva Math \citep{lewkowycz2022} & 3 & 21 & 1 & 12 & 37 & 9.25\% \\
Matrix Operations$^{*}$ & 0 & 0 & 32 & 0 & 32 & 8.00\% \\
College Math \citep{tang2024} & 7 & 17 & 2 & 3 & 29 & 7.25\% \\
AGIEval SAT Math \citep{zhong2024} & 7 & 3 & 1 & 6 & 17 & 4.25\% \\
Arithmetic Calculation$^{*}$ & 1 & 1 & 13 & 0 & 15 & 3.75\% \\
ASDiv \citep{miao2020} & 3 & 1 & 0 & 8 & 12 & 3.00\% \\
MathQA \citep{amini2019} & 2 & 1 & 0 & 9 & 12 & 3.00\% \\
MATH \citep{hendrycks2021} & 3 & 7 & 0 & 0 & 10 & 2.50\% \\
Mixed Calculation$^{*}$ & 9 & 0 & 0 & 0 & 9 & 2.25\% \\
AQuA-RAT \citep{ling2017} & 3 & 2 & 0 & 3 & 8 & 2.00\% \\
U-MATH (text-only subset) \citep{chernyshev2025} & 1 & 4 & 1 & 2 & 8 & 2.00\% \\
OlympiadBench Math \citep{he2024} & 2 & 3 & 0 & 2 & 7 & 1.75\% \\
SAT Math (May 2023) \citep{mcaleste2023} & 0 & 2 & 0 & 5 & 7 & 1.75\% \\
2023 Gaokao Math (English) \citep{liao2024} & 2 & 1 & 0 & 3 & 6 & 1.50\% \\
AGIEval Math \citep{zhong2024} & 0 & 2 & 1 & 2 & 5 & 1.25\% \\
Custom Operations (Supplementary)$^{*}$ & 1 & 4 & 0 & 0 & 5 & 1.25\% \\
Omni-MATH \citep{gao2025} & 0 & 2 & 1 & 2 & 5 & 1.25\% \\
AMC 10/12 \citep{aops2026} & 1 & 2 & 0 & 0 & 3 & 0.75\% \\
MATH-500 \citep{lightman2024} & 1 & 2 & 0 & 0 & 3 & 0.75\% \\
TheoremQA \citep{chen2023} & 0 & 1 & 1 & 1 & 3 & 0.75\% \\
GSM8K \citep{cobbe2021} & 1 & 1 & 0 & 0 & 2 & 0.50\% \\
SVAMP \citep{patel2021} & 1 & 0 & 0 & 1 & 2 & 0.50\% \\
AIME 2024 \citep{aime2024} & 0 & 0 & 0 & 1 & 1 & 0.25\% \\
MAWPS \citep{koncel2016} & 1 & 0 & 0 & 0 & 1 & 0.25\% \\
\midrule
\textbf{Total} & \textbf{100} & \textbf{100} & \textbf{100} & \textbf{100} & \textbf{400} & \textbf{100.00\%} \\
\bottomrule
\end{tabular}
\caption{Sources and empirical resource levels of the mathematics set.}\label{tab:C1}
{\par\smallskip\tablenotesize\raggedright \textit{Note:} $^{*}$ marks programmatically constructed data. ``BBEH-style'' denotes questions constructed in the style of the task types of BIG-Bench Extra Hard (BBEH; \citealp{kazemi2025}); they are not taken directly from the public BBEH set. MATH and MATH-500 are listed separately following the records of the evaluation set.\par}
\end{table*}

\subsection{Algorithms}\label{app:C.2}
\begin{table*}[t]
\centering
\begin{tabular}{l c c c c c c}
\toprule
\textbf{Task type} & \textbf{L1} & \textbf{L2} & \textbf{L3} & \textbf{L4} & \textbf{Total} & \textbf{Share of category} \\
\midrule
Run-Length String Compression & 3 & 2 & 3 & 39 & 47 & 11.75\% \\
Bitwise Operations & 5 & 7 & 2 & 31 & 45 & 11.25\% \\
24 Game & 1 & 2 & 18 & 11 & 32 & 8.00\% \\
String Decoding & 4 & 7 & 2 & 11 & 24 & 6.00\% \\
Subset Sum & 3 & 10 & 10 & 1 & 24 & 6.00\% \\
Edit Distance & 1 & 5 & 16 & 0 & 22 & 5.50\% \\
Parentheses Matching & 8 & 8 & 3 & 1 & 20 & 5.00\% \\
Inversion Counting & 3 & 1 & 15 & 0 & 19 & 4.75\% \\
Stack-Based DSL Program Tracing & 9 & 4 & 3 & 1 & 17 & 4.25\% \\
CSV Table Question Answering & 10 & 4 & 2 & 0 & 16 & 4.00\% \\
Fermat's Little Theorem Application & 0 & 3 & 13 & 0 & 16 & 4.00\% \\
Palindrome Checking & 10 & 2 & 0 & 2 & 14 & 3.50\% \\
JSON Data Question Answering & 7 & 3 & 1 & 1 & 12 & 3.00\% \\
Character Frequency Counting & 4 & 3 & 3 & 0 & 10 & 2.50\% \\
String Matching & 4 & 4 & 1 & 1 & 10 & 2.50\% \\
Greatest Common Divisor & 4 & 5 & 0 & 0 & 9 & 2.25\% \\
System of Congruences & 2 & 6 & 0 & 0 & 8 & 2.00\% \\
Base Conversion & 2 & 5 & 0 & 0 & 7 & 1.75\% \\
Regular Expression Matching & 1 & 5 & 0 & 1 & 7 & 1.75\% \\
Median Calculation & 4 & 0 & 2 & 0 & 6 & 1.50\% \\
Merging Sorted Arrays & 1 & 3 & 2 & 0 & 6 & 1.50\% \\
Sorting & 1 & 4 & 1 & 0 & 6 & 1.50\% \\
Collatz Sequence Iteration Count & 1 & 4 & 0 & 0 & 5 & 1.25\% \\
Least Common Multiple & 3 & 0 & 2 & 0 & 5 & 1.25\% \\
Next Greater/Smaller Element & 4 & 1 & 0 & 0 & 5 & 1.25\% \\
Binomial Coefficient Calculation & 3 & 1 & 0 & 0 & 4 & 1.00\% \\
Range Sum & 2 & 1 & 1 & 0 & 4 & 1.00\% \\
\midrule
\textbf{Total} & \textbf{100} & \textbf{100} & \textbf{100} & \textbf{100} & \textbf{400} & \textbf{100.00\%} \\
\bottomrule
\end{tabular}
\caption{Task types and empirical resource levels of the algorithm set.}\label{tab:C2}
\end{table*}

\noindent All algorithm questions are programmatically constructed and cover 27 task types, including string processing, array operations, numerical computation, bitwise operations, structured-data question answering, and program tracing. Table~\ref{tab:C2} lists the level distribution and share of each task type.

\subsection{Logic}\label{app:C.3}

Table~\ref{tab:C3} lists the sources of the logic questions and their level distribution.

\begin{table*}[t]
\centering
\begin{tabular}{l c c c c c c}
\toprule
\textbf{Source} & \textbf{L1} & \textbf{L2} & \textbf{L3} & \textbf{L4} & \textbf{Total} & \textbf{Share of category} \\
\midrule
Reasoning Gym \citep{stojanovski2025} & 26 & 37 & 60 & 9 & 132 & 33.00\% \\
SATBench \citep{wei2025b} & 6 & 31 & 23 & 50 & 110 & 27.50\% \\
ZebraLogic \citep{lin2025} & 22 & 12 & 12 & 39 & 85 & 21.25\% \\
AutoLogi \citep{zhu2025} & 21 & 17 & 5 & 2 & 45 & 11.25\% \\
Multi-LogiEval \citep{patel2024} & 25 & 3 & 0 & 0 & 28 & 7.00\% \\
\midrule
\textbf{Total} & \textbf{100} & \textbf{100} & \textbf{100} & \textbf{100} & \textbf{400} & \textbf{100.00\%} \\
\bottomrule
\end{tabular}
\caption{Sources and empirical resource levels of the logic set.}\label{tab:C3}
{\par\smallskip\tablenotesize\raggedright \textit{Note:} AutoLogi, ZebraLogic, and SATBench originally ask for a complete solution. All AutoLogi and ZebraLogic items and 78 of the 110 SATBench items keep the original constraints but ask about a single fact: AutoLogi items ask which of four statements must, cannot, or could hold; ZebraLogic items ask for one cell of the solution grid, as a multiple-choice or short-answer question; SATBench items ask whether the constraints have no solution or whether a described event holds in every solution, in none, or only in some. Answers are computed by solvers (enumeration with AutoLogi's verifier, a constraint solver, and a SAT solver, respectively). \par}
\end{table*}
\subsection{Science}\label{app:C.4}

Table~\ref{tab:C4} lists the sources of the science questions and their level distribution.

\begin{table*}[t]
\centering
\begin{tabular}{l c c c c c c}
\toprule
\textbf{Source} & \textbf{L1} & \textbf{L2} & \textbf{L3} & \textbf{L4} & \textbf{Total} & \textbf{Share of category} \\
\midrule
SciBench \citep{wang2024} & 40 & 55 & 48 & 19 & 162 & 40.50\% \\
UGPhysics \citep{xu2025} & 23 & 20 & 21 & 30 & 94 & 23.50\% \\
MatSciBench \citep{zhang2026} & 9 & 15 & 30 & 35 & 89 & 22.25\% \\
ChemBench \citep{mirza2025} & 28 & 9 & 1 & 3 & 41 & 10.25\% \\
CFE-Bench \citep{gao2026} & 0 & 1 & 0 & 13 & 14 & 3.50\% \\
\midrule
\textbf{Total} & \textbf{100} & \textbf{100} & \textbf{100} & \textbf{100} & \textbf{400} & \textbf{100.00\%} \\
\bottomrule
\end{tabular}
\caption{Sources and empirical resource levels of the science set.}\label{tab:C4}
\end{table*}
\subsection{Question Answering}\label{app:C.5}

Table~\ref{tab:C5} lists the sources of the question-answering questions and their level distribution.

\begin{table*}[t]
\centering
\begin{tabular}{l c c c c c c}
\toprule
\textbf{Source} & \textbf{L1} & \textbf{L2} & \textbf{L3} & \textbf{L4} & \textbf{Total} & \textbf{Share of category} \\
\midrule
HotpotQA \citep{yang2018} & 25 & 32 & 34 & 30 & 121 & 30.25\% \\
2WikiMultiHopQA \citep{ho2020} & 25 & 30 & 34 & 30 & 119 & 29.75\% \\
MuSiQue-Ans \citep{trivedi2022} & 25 & 16 & 26 & 29 & 96 & 24.00\% \\
Bamboogle \citep{press2023} & 25 & 3 & 6 & 11 & 45 & 11.25\% \\
Natural Questions \citep{kwiatkowski2019} & 0 & 7 & 0 & 0 & 7 & 1.75\% \\
PopQA \citep{mallen2023} & 0 & 6 & 0 & 0 & 6 & 1.50\% \\
TriviaQA \citep{joshi2017} & 0 & 6 & 0 & 0 & 6 & 1.50\% \\
\midrule
\textbf{Total} & \textbf{100} & \textbf{100} & \textbf{100} & \textbf{100} & \textbf{400} & \textbf{100.00\%} \\
\bottomrule
\end{tabular}
\caption{Sources and empirical resource levels of the question-answering set.}\label{tab:C5}
\end{table*}

\end{document}